\documentclass[12pt,a4paper,final]{article}

\usepackage[utf8]{inputenc}
\usepackage[left=2.5cm,right=2.5cm,top=2.5cm,bottom=2.5cm]{geometry}
\usepackage{amsmath}
\usepackage{amsfonts}
\usepackage{amssymb}
\usepackage{caption}
\usepackage{graphicx}
\usepackage{placeins}
\usepackage{setspace}
\usepackage{float}
\usepackage{tikz}
\usetikzlibrary{shapes.geometric, arrows.meta, positioning, fit, calc}
\usepackage{url}
\usepackage{booktabs}
\usepackage{makecell}
\usepackage{xcolor}

\usepackage{natbib}
\bibpunct[: ]{(}{)}{;}{a}{}{;}

\tikzset{
  stepbox/.style = {rectangle, rounded corners, draw, align=center, text width=33mm,
                  minimum height=19mm, font=\footnotesize\linespread{0.95}\selectfont},
  note/.style  = {rectangle, draw, dashed, align=center, font=\footnotesize},
  arrow/.style = {-{Latex[length=2.5mm]}, line width=0.4pt}
}

\begin{document}

\Large
\begin{center}
Not All Texts Are Equally Hard: Propagating Text-Specific Classification Error with a Frontier-Model Silver Standard

\vspace{20pt}
\large
Andreas Dür and Martín Cortina-Escudero

\vspace{10pt}

\small
Department of Political Science, University of Salzburg\\
\end{center}
\normalsize

\begin{abstract}
\noindent
Researchers often classify large text corpora with small open-weight language models, report an F1 score from a hand-coded validation sample, and then treat the predicted labels as error-free. We instead propose a four-step approach that carries classification error into downstream analyses while accounting for differences in classification difficulty across texts: classify the corpus with an open-weight model; use two frontier models to create a silver standard for a sample; model disagreements between the open-weight model and this standard using covariates available for every text; and propagate the resulting text-specific error probabilities through Monte Carlo simulation. 
Applied to 35,550 articles of trade agreements, an error model trained on 2,505 silver-coded articles predicts deviations from expert coding about as well as, or better than, one trained on approximately 500 expert-coded articles. The approach yields wider uncertainty intervals for results built from difficult texts and narrower intervals for those built from easy ones. With limited human coding, it allows researchers to go beyond reporting classification accuracy to quantifying uncertainty in their substantive conclusions.
\end{abstract}


\vspace{1cm}

\noindent\textbf{Acknowledgments:} We are grateful to Mehmet Yavuz for comments on an earlier version of this paper and Helena Schachinger and Fedir Maksymiuk for help with the manual coding of articles for validation purposes. This research was funded in whole or in part by the Austrian Science Fund (FWF) 10.55776/PIN4152524. The authors acknowledge the computational resources and services provided by Salzburg Collaborative Computing (SCC), funded by the Federal Ministry of Education, Science and Research (BMBWF) and the State of Salzburg.

\doublespacing

\section{Introduction}

Large language models (LLMs) have become a standard tool for classifying political texts. Indeed, frontier models perform at or near the level of trained human coders on many annotation tasks \citep{gilardi2023chatgpt, tornberg2024large, benoit2025using}. For large corpora, however, frontier models are expensive and hard to reproduce, because proprietary models change and are retired \citep{spirling2023why, bisbee2026what}. Many researchers therefore classify their corpus with smaller open-weight models, report accuracy or an F1 score from a hand-coded validation sample, and then use the predicted labels as if they were error-free.

This practice can bias downstream estimates and produces confidence intervals that are too narrow \citep{egami2024using, teblunthuis2024misclassification, battaglia2025inference}. Existing approaches follow three strategies: combining predicted labels with gold-standard labels on a random subsample of texts \citep{egami2024using, angelopoulos2023prediction}; dispensing with gold-standard labels by combining several imperfect measurements under explicit identification assumptions \citep{egami2026debiased}; or reporting bounds or sensitivity analyses that characterize how downstream results vary under annotation uncertainty, rather than point-identifying a corrected estimate \citep{bisbee2026what, nakamura2026observational}. Gold standards, however, are costly and often less golden than their name suggests, as they rest on one or two coders who frequently disagree \citep{bisbee2026what, nakamura2026observational}.

We propose a simple and transparent alternative that corrects the labels of an open-weight model without a gold standard. Two frontier models code a sample of texts and thereby create a silver standard, a relatively inexpensive reference classification. Against this silver standard, we model on which texts the open-weight model, which classifies the whole corpus, tends to go wrong. Since errors are not equally likely for every text, a single corpus-wide error rate is too pessimistic for easy texts and too optimistic for hard ones. To the extent that classification difficulty can be predicted from features available for every text, each text receives its own error probability, which is then carried forward into any quantities built from the labels. Unlike bounds, this results in corrected estimates with intervals that are wider for units of hard texts than for units of easy ones. Because the silver standard is relatively cheap, the sample can be large enough to estimate such a model precisely. Since the procedure corrects toward the silver standard, however, some human coding to audit it remains essential.

We illustrate our approach by classifying articles of preferential trade agreements (PTAs) as ambitious and as obligatory. Two frontier models coded 3,000 articles, about 500 of which an expert and two research assistants also coded. Confirming recent findings \citep{nakamura2026observational}, the frontier models are about as accurate as the research assistants, and texts that are hard for one coder tend to be hard for others. Our main results are that an error model estimated against the silver standard predicts the open-weight model's deviations from the expert about as well as one estimated against the expert coding for ambition, and better for obligation, and that the open-weight model's self-reported probability for its label is a strong predictor of its errors. Text-specific error rates result in narrower intervals for groups of easy articles and wider intervals for groups of hard ones. In our application, each frontier model reads the codebook somewhat differently from the expert, but their combination comes close to the expert-based corpus totals. 

\section{A Four-Step Approach}

\begin{figure}[htbp]
\centering
\begin{tikzpicture}[node distance=4mm and 4mm]
  \node[stepbox] (s1) {\textbf{1. Classify corpus}\\[2pt] open-weight model,\\ all $N$ texts: $\hat{y}_i$};
  \node[stepbox, right=of s1] (s2) {\textbf{2. Silver standard}\\[2pt] two frontier models,\\ sample of $n$ texts: $s_i$};
  \node[stepbox, right=of s2] (s3) {\textbf{3. Error model}\\[2pt] logit of $D_i = |s_i - \hat{y}_i|$\\ on $\hat{y}_i$ and $X_i$: $\pi_i$};
  \node[stepbox, right=of s3] (s4) {\textbf{4. Propagate}\\[2pt] flip $\hat{y}_i$ with prob.\ $\pi_i$,\\ recompute $\theta$; repeat};
  \draw[arrow] (s1) -- (s2);
  \draw[arrow] (s2) -- (s3);
  \draw[arrow] (s3) -- (s4);
  \node[note, text width=80mm, anchor=north] (x) at ($(s3.south)!0.5!(s4.south) + (0,-9mm)$)
    {Covariates $X_i$ observed for all $N$ texts:\\ topic, language, year, length, author, dictionary signal,\\ self-reported probability or repeated open-weight runs};
  \draw[arrow] (x.north -| s3.south) -- (s3.south);
  \draw[arrow] (x.north -| s4.south) -- (s4.south);
  \node[note, text width=50mm, above=7mm of s2] (h) {Human audit\\ of the silver standard};
  \draw[arrow, dashed] (h) -- (s2);
\end{tikzpicture}
\caption{Propagating text-specific classification error with a silver standard}
\label{fig:approach}
\end{figure}
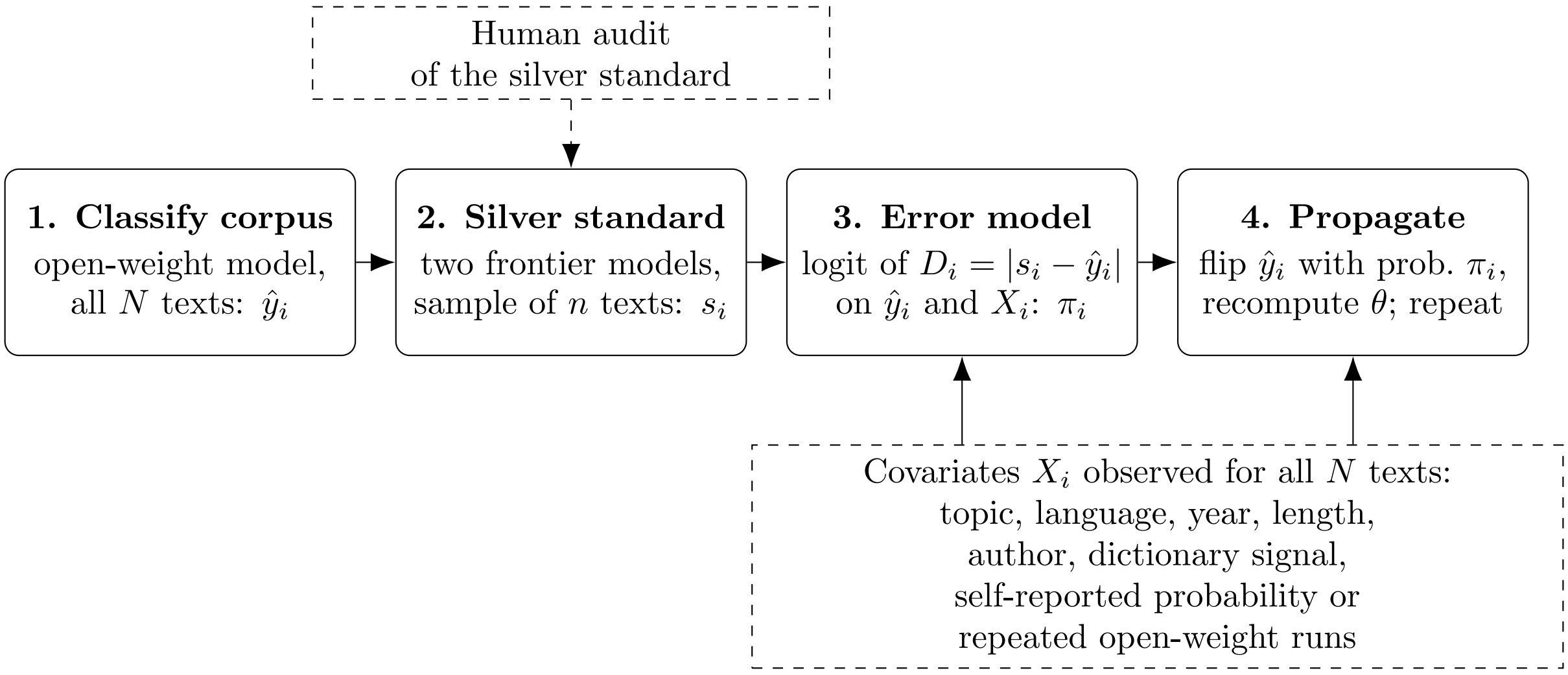

Figure~\ref{fig:approach} summarizes our approach. We use $\hat{y}_i$ to refer to the label that the open-weight model assigns to text $i$ in a corpus of $N$ texts. The silver-standard label for the $n$ texts in a sample is denoted as $s_i$ and $X_i$ is a vector of covariates observed for all $N$ texts.

In step one, an open-weight model labels all $N$ texts, and the researcher records covariates that plausibly relate to classification difficulty, such as language, date, length, or author. Particularly useful are signals of how hard the model found a text: its own estimate of the probability that a text belongs to the category; agreement between two runs; or, for very large corpora, whether a dictionary agrees with the label. Step three analyzes which of these signals predict errors.

In step two, two frontier models from different providers classify a sample of $n$ texts with the same definitions. The silver standard is the average of their labels, so that a disagreement between them counts as half an error. If the sample is stratified, the error model conditions on the strata or is weighted to the corpus. The sample needs to contain enough disagreements with the open-weight model, because the error model learns from them. In turn, this means that the sample size needs to be larger, the fewer disagreements there are between the frontier models and the smaller open-weight model. 

In step three, we model $D_i = |s_i - \hat{y}_i|$, which is 0, 0.5, or 1, with a fractional logistic regression on $\hat{y}_i$ and $X_i$. This regression results in the probability $\pi_i$ that the open-weight label disagrees with the silver standard. Including $\hat{y}_i$ as a predictor allows for false positives and false negatives to occur at different rates. To avoid overfitting when disagreements are few, we shrink the covariate coefficients toward zero, choosing the amount by cross-validation against the silver standard (Online Appendix A).

Disagreement with the silver standard is not necessarily the same as error. This is only so if, conditional on $\hat{y}_i$ and $X_i$, the silver standard on average assigns the correct labels. If both frontier models share a misreading of the codebook, a larger sample only adds precision around a biased reference. The propagated uncertainty that our approach estimates is therefore conditional on the silver standard. An informal human audit of a small sample is necessary to check the assumption that the silver standard captures what it is supposed to capture.\footnote{As this small sample still needs to capture all labels, purposive sampling might be necessary.} 
If this informal check reveals systematic deviances, the silver standard's own error rates relative to the human coding could be estimated and propagated as well (but this requires a sufficiently large sample of human coded texts).

The assumption also clarifies what the error model captures. A text can be difficult to classify although its correct label is clear, for instance because it is written in another language or in convoluted legal prose. Or it can be ambiguous, so that the codebook allows more than one defensible label. The error model treats both the same way: it predicts deviations from the target classification, independent of their source. For ambiguous texts, this presupposes that the researcher's operationalization singles out one label. Where it does not, bounds that leave ambiguous texts undetermined are the alternative \citep{nakamura2026observational}.

In step four, we draw a set of error-model coefficients from a bootstrap of the silver-standard sample in each of $M$ Monte Carlo draws. We then compute $\pi_i$ for every text, flip each $\hat{y}_i$ with probability $\pi_i$, and recompute the quantity of interest $\theta$, such as a count or a share. The mean of the draws is a corrected estimate, whereas their 2.5th and 97.5th percentiles form a 95\% interval. This approach is akin to multiple imputation \citep{blackwell2017unified}, as it corrects the point estimate when errors are asymmetric and gives wider intervals to units made up of hard texts. If the labels are used in a regression, two further steps are required: combining the within- and between-draw variance and including the variables of the downstream regression in the error model (Online Appendix A). The latter is necessary to preserve their relationships with the classified outcome or explanatory variable. Note that as presented here, the draws treat errors as independent across texts given the covariates; where texts are nested in larger units, this dependence can be estimated and propagated, as we show below.

\section{Application: Ambition and Obligation in Trade Agreements}

\subsection{Data}

Our text corpus is composed of the full texts of the PTAs in the DESTA dataset \citep{Dur.Baccini.ea.2014}, split into articles. GPT-OSS-20B, an open-weight model, assigned each article to one of seven topics (such as trade in goods or investment) or to a residual category, and classified the articles in the seven topics as ambitious or not and as obligatory or not.\footnote{To simplify the illustration, we treat the topic assignments as correct throughout. We drop articles of agreements without a signature year, which leaves 35,550 articles (Online Appendix B).} An article is ambitious if it asks the parties to do something they would not do otherwise in order to integrate their markets, for example to eliminate substantially all tariffs. By contrast, definitions, transparency provisions, general cooperation language, and exceptions are not ambitious. Each topic has its own ambition prompt. An article is obligatory if it imposes at least one clear duty or prohibition, typically signaled by mandatory language such as ``shall''. Online Appendix D reproduces two of the prompts.

The silver-standard sample consists of 3,000 articles, stratified by topic and GPT-OSS ambition label. We instructed Claude Opus 5.5 \citep{anthropic2026opus55} and GPT-6 Astra \citep{openai2026astra} to code each article once with the same definitions and to rate each label as clear or borderline (Online Appendix B). For a stratified random subset of 495 articles, we also have human codings. We treat the coding of one of the authors as the gold standard. Moreover, two research assistants coded the same articles, which allows us to analyze consistency across human codings.

As covariates in the error model, we use topic, GPT-OSS's self-reported probability that its label is wrong, dictionary signal, and language (English or not). For the self-reported probability, in a separate run but otherwise using the same instructions, we asked GPT-OSS to estimate the probability that an article is ambitious (obligatory).\footnote{We also asked GPT-OSS to rate its own labels as clear or borderline, but GPT-OSS rated nearly all as clear.} The self-reported probability that its label is wrong is this estimate for articles it labels not ambitious (not obligatory) and one minus it for the others. The dictionary signal captures whether a topic-specific dictionary contradicts the GPT-OSS label for ambition, whereas for obligation, we rely on the log number of mandatory-language cues (Online Appendix B). Signature year and article length barely changed the cross-validated fit against the silver standard, so we omit them (Online Appendix C).

\subsection{How Good Is the Silver Standard?}

Compared with the gold standard (Online Appendix C, Table C1), Claude Opus 5.5 classifies 93\% (ambition) and 94\% (obligation) of the articles correctly (i.e., in line with the expert coding), GPT-6 Astra 91\% and 92\%, and the two research assistants between 87\% and 93\%. On average, a frontier-model label is 2.0 (ambition) and 1.8 (obligation) percentage points more accurate than a research-assistant label, with 95\% intervals from $-0.4$ to about 4. This means that the frontier models are about as accurate as trained student coders, possibly somewhat more \citep[see also][]{nakamura2026observational}. Repeated runs also agree closely: two runs of Claude Opus 5 agree at $\kappa = 0.92$ and $0.89$, the two research assistants at only $0.63$ and $0.51$. GPT-OSS-20B is clearly less accurate on ambition (82\%) but about as accurate on obligation (92\%).

The expert and the research assistants disagree on 7--13\% of the articles. This can reflect ambiguous texts, texts with properties that may make classification difficult, but also mistakes or instructions that allow different readings. We therefore treat the expert coding not as the ground truth, but as the target classification, the expert's operationalization of the codebook, and call deviations from it errors. %

\subsection{Classification Difficulty Is Partly Shared Across Coders}

Whether texts are hard because they are ambiguous or because their correct label is hard to discern, different coders should err on the same texts. Three signals that require no gold standard confirm this (Online Appendix C, Figure C1). Where the two frontier models disagree (8\% of the articles), the ambition error rate of GPT-OSS-20B rises from 14\% to 57\%; and where Claude or Astra rates its label as borderline, it rises from 8\% to 37\% and from 11\% to 39\%. Obligation shows the same pattern, and the research assistants' error rates roughly double or triple. A borderline rating by either frontier model flags about three quarters of GPT-OSS's errors. These confirm that, as \citet{nakamura2026observational} find across 14 political science tasks, a single corpus-wide error rate misrepresents the uncertainty of individual texts.

\subsection{Predicting Where the Open-Weight Model Errs}

\begin{figure}[htbp]
\centering
\includegraphics[width=\linewidth]{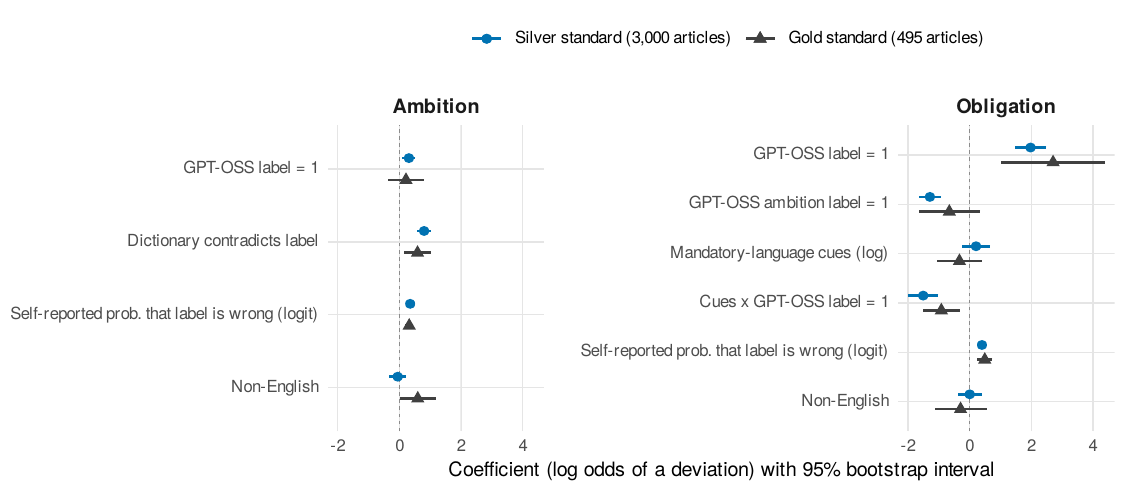}
\caption{Predicting GPT-OSS's deviations from the silver and the gold standard}
\label{fig:coefs}
\caption*{\footnotesize Notes: Coefficients of fractional logistic regressions with 95\% bootstrap intervals; topic fixed effects not shown. Estimates: Online Appendix C, Table C2.}
\end{figure}

Figure~\ref{fig:coefs} shows the error models, estimated against the silver standard (all 3,000 articles) and, for comparison, against the gold standard (495 articles). The coefficients show which type of articles GPT-OSS tends to get wrong. GPT-OSS's self-reported probability that its label is wrong predicts its deviations from both standards, with similar coefficients on the logit scale (ambition: 0.35 against the silver and 0.32 against the gold standard; obligation: 0.40 and 0.49). An increase in this self-reported probability from 5\% to 50\% thus roughly triples the odds of a deviation from the silver standard. For ambition, GPT-OSS also errs more often when it labels an article as ambitious and when the dictionary contradicts its label. For obligation, mandatory-language cues make GPT-OSS's ``obligatory'' labels much less likely to be wrong, again with similar slopes against the silver and the gold standard ($-1.29$ and $-1.24$, the sum of the main effect and the interaction). The two references also lead to different estimates, however: for ambition, the silver-based model gives more weight to the dictionary signal (0.80 vs.\ 0.59) and none to non-English texts ($-0.06$ vs.\ 0.59).

The decisive question is whether an error model trained against the silver standard predicts the open-weight model's deviations from the expert. To answer it without overlap, we estimate the error model on the 2,505 silver-coded articles without expert coding and evaluate it on the 495 expert-coded articles (Table~\ref{tab:errmodel_cv}); for the corpus, we later use all 3,000 articles. The AUC is the probability that a randomly chosen article on which GPT-OSS errs receives a higher predicted error probability than a randomly chosen article on which it does not (0.5: no better than chance; 1: perfect ranking). The Brier score is the mean squared difference between predicted error probabilities and observed errors; we report how much a model reduces it relative to a single error rate for all articles. For ambition, the text-specific model ranks articles by their risk of error with an AUC of 0.72, compared with 0.70 for the same model trained against the gold standard (by cross-validation within the 495 articles) and 0.56 for the conventional model. The conventional model uses only the GPT-OSS label, that is, it assigns one error rate to all articles that GPT-OSS labels ambitious and another to all articles it labels not ambitious (and likewise for obligation). The text-specific model reduces the Brier score by 8.6\%, compared with 6.7\% and 0.8\%. For obligation, it ranks articles better (AUC of 0.85 vs.\ 0.80 and 0.54) and reduces the Brier score by 14.5\% (vs.\ 10.3\% and 0.1\%). The differences in the Brier score between the silver- and the gold-trained models are not statistically significant (ambition: 1.4 points, 95\% interval $-0.8$ to $3.9$; obligation: 4.2 points, $-2.3$ to $9.0$), but the silver-trained model ranks obligation errors significantly better (AUC difference of 0.06, from 0.03 to 0.10).\footnote{Bootstrap with resampling of agreements, using gold-trained predictions averaged over the cross-validation repetitions (hence slightly different values than in Table~\ref{tab:errmodel_cv}).} A silver-standard sample of about 2,500 articles thus performs comparably to or better than an expert coding of about 500 articles, because it offers five to six times as many deviations to learn from.

\begin{table}[htbp]
\centering
\caption{Out-of-sample prediction of GPT-OSS's errors against the gold standard}
\label{tab:errmodel_cv}
\small
\begin{tabular}{llcccccc}
\toprule
 & & \multicolumn{3}{c}{\textbf{Ambition}} & \multicolumn{3}{c}{\textbf{Obligation}} \\
\cmidrule(lr){3-5} \cmidrule(lr){6-8}
\textbf{Trained against (articles)} & \textbf{Error model} & AUC & Skill & Bias & AUC & Skill & Bias \\
\midrule
Gold standard (495, cross-validated) & Conventional & 0.56 & 0.5 & 0.0 & 0.53 & -0.2 & 0.0 \\
Gold standard (495, cross-validated) & Text-specific & 0.70 & 6.7 & 0.0 & 0.80 & 10.3 & 0.0 \\
\addlinespace
Claude + Astra (2,505) & Conventional & 0.56 & 0.8 & -0.8 & 0.54 & 0.1 & +1.5 \\
Claude + Astra (2,505) & Text-specific & 0.72 & 8.6 & -0.9 & 0.85 & 14.5 & +1.1 \\
\addlinespace
Claude Opus 5.5 alone (2,505) & Text-specific & 0.72 & 8.9 & -0.5 & 0.82 & 16.8 & +1.3 \\
GPT-6 Astra alone (2,505) & Text-specific & 0.72 & 7.9 & -1.3 & 0.83 & 8.5 & +0.8 \\
\bottomrule
\end{tabular}
\caption*{\footnotesize Notes: Evaluated on the 495 expert-coded articles. Gold standard: repeated 10-fold cross-validation within these articles, with the most favorable prior scale. Silver standard: trained on the 2,505 other articles. Skill: percentage reduction in the Brier score relative to a single error rate; bias: mean predicted minus observed error rate (percentage points). Conventional: error rate depends only on the GPT-OSS label; text-specific: covariates as in Figure~\ref{fig:coefs}.}
\end{table}

\begin{figure}[htbp]
\centering
\includegraphics[width=0.85\linewidth]{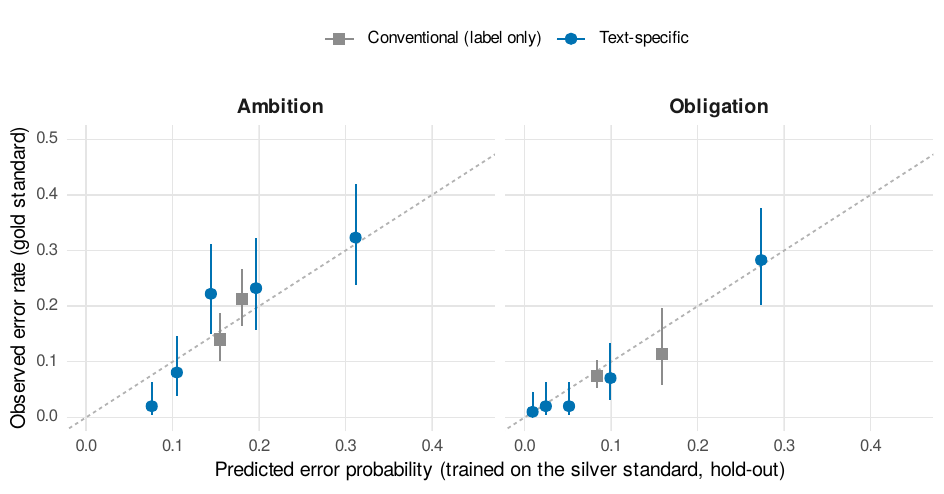}
\caption{Predicted and observed error rates of GPT-OSS-20B}
\label{fig:calibration}
\caption*{\footnotesize Notes: 495 expert-coded articles; models trained on the 2,505 other articles. Text-specific: quintiles of predicted error probability; conventional: one point per GPT-OSS label. Bars: 95\% Jeffreys intervals.}
\end{figure}

Figure~\ref{fig:calibration} allows for an interpretation of these numbers. From the quintile with the lowest predicted difficulty to the quintile with the highest predicted difficulty, the observed error rate of GPT-OSS-20B increases from 2\% to 32\% for ambition and from 1\% to 28\% for obligation. The conventional model distinguishes only two groups: articles that GPT-OSS labels not ambitious, with an observed error rate of 14\%, and articles it labels ambitious, with 21\% (obligation: 11\% for articles labeled not obligatory and 7\% for those labeled obligatory).

Combining the two frontier models matters in our application. Their opposite readings of the obligation codebook lead to opposite error patterns: against Claude, GPT-OSS's ``obligatory'' labels are more often wrong than its ``not obligatory'' ones (10\% vs.\ 8\%), against Astra much less often (6\% vs.\ 25\%), and against the expert somewhat less often (7\% vs.\ 11\%). Their combination then gets the direction right (8\% vs.\ 16\%). Our data do not allow us to say whether this generalizes beyond our application.

Three further results merit discussion (Online Appendix C). First, the gains from text-specific error rates increase with the sample size: the reduction in the Brier score rises from 5.0\% with 250 articles to 8.1\% with 1,000 and 8.6\% with 2,505 for ambition, and from 8.6\% to 13.7\% and 14.5\% for obligation. Second, the gains depend on the covariates (Online Appendix C, Table C3). Without GPT-OSS's self-reported probability, the AUC falls to 0.65 (ambition) and 0.77 (obligation), and the Brier score reduction falls to 4.1\% and 6.8\%; without the dictionary signal, the AUC falls to 0.70 and 0.81, and the Brier score reduction falls to 6.1\% and 8.5\%. The frontier models' borderline ratings would add further information (AUC of 0.81 and 0.88), but in our illustration we produced them only for the sample. Third, the self-reported probabilities need calibration: used directly as error probabilities, they predict GPT-OSS's errors worse than a single error rate (Brier score 13\% and 3\% higher), and summed over the corpus, they barely change the number of obligatory articles (27,862 vs.\ 28,046; corrected: 26,323). 

\subsection{Downstream Consequences: Chapter-Level Counts}
\label{sec:downstream}

\begin{figure}[htbp]
\centering
\includegraphics[width=\linewidth]{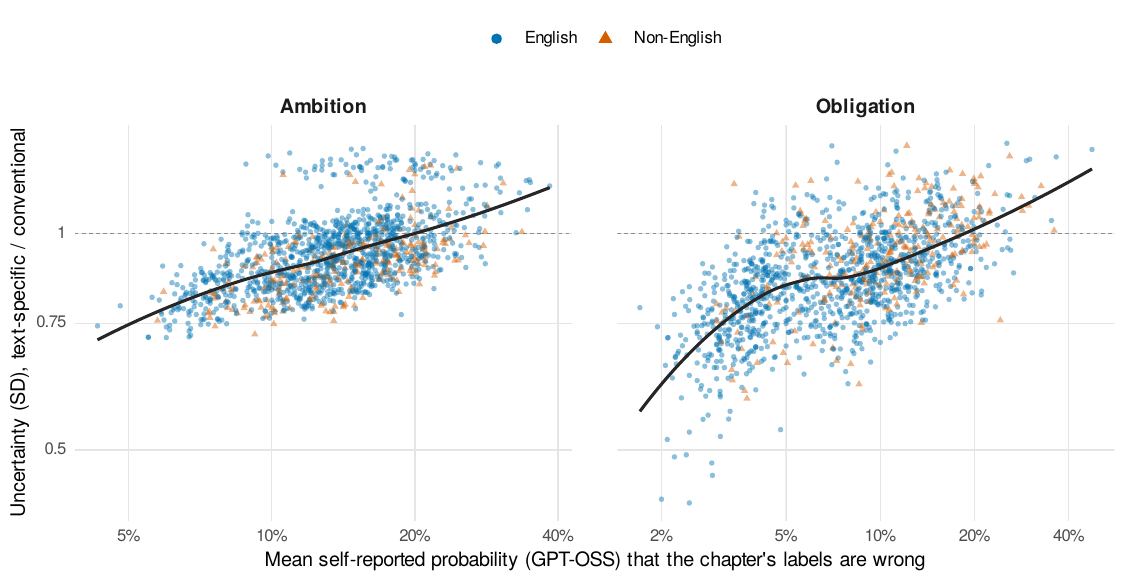}
\caption{Uncertainty of chapter-level counts under the text-specific relative to the conventional error model}
\label{fig:downstream}
\caption*{\footnotesize Notes: Chapters with at least ten articles; 2,000 draws; independent errors. x-axis: mean over the chapter's articles of GPT-OSS's self-reported probability that its label is wrong. Log scales; line: loess fit.}
\end{figure}

We now propagate the silver-trained error models to all 35,550 articles and count the ambitious and the obligatory articles in each chapter. By chapter, we mean the articles of one agreement that GPT-OSS assigns to the same topic (e.g., the trade-in-goods articles of the USMCA), not necessarily a chapter of the treaty text. The two error models yield different corrected counts and intervals for the same chapter (Online Appendix C, Figure C2). Figure~\ref{fig:downstream} shows that these differences are systematic and go in both directions. Across the 1,362 chapters with at least ten articles, the standard deviation of a chapter count under the text-specific model ranges from 81\% to 107\% (ambition) and from 72\% to 106\% (obligation) of that under the conventional model (10th to 90th percentile). Importantly, this ratio rises with GPT-OSS's mean self-reported probability that a chapter's labels are wrong: the text-specific model assigns more uncertainty to chapters consisting largely of hard articles and less to chapters of easy ones, whereas the conventional model, which knows only a chapter's size and its mix of GPT-OSS labels, treats both as equally uncertain.

To analyze whether the text-specific intervals are more accurate or merely different, we group the 495 expert-coded articles into pseudo-chapters of about 20 articles of similar predicted difficulty and repeat the random grouping 100 times (Online Appendix C, Table C4).\footnote{We note that this check has limitations, as it only rearranges the same articles and lacks the dependence of real chapters.} For ambition, both models cover the gold count in 96--98\% of the pseudo-chapters, but the text-specific intervals are narrower in the easiest quintile and wider in the hardest, with coverage of 100\% and 99\%. For obligation, the text-specific model raises coverage from 92\% to 97\%, mainly in the hardest quintile, where the conventional intervals cover only 64\% (text-specific: 95\%), even though its intervals are narrower on average. It also improves the continuous ranked probability score, which evaluates the full predictive distribution, by 12\% (ambition) and 47\% (obligation).

Errors also likely cluster within agreements, as articles from the same agreement share drafting conventions and language. Because the silver-standard sample contains several articles from many agreements, we can add an agreement-level random effect to the error model (Online Appendix A). Propagating it raises the standard deviation of chapter counts by 20\% (ambition) and 43\% (obligation). In an application where several text segments come from the same larger text, we therefore recommend such cluster-adjusted intervals (Online Appendix C, Figure C2). In Figure~\ref{fig:downstream}, we show the independent version to isolate the role of text-specific error rates.

Would a gold standard have led to different results? With an error model trained against the expert coding of the 495 articles, the corrected chapter shares differ from the silver-based ones by 1.2 (ambition) and 1.9 (obligation) percentage points on average; the raw GPT-OSS shares differ by 4.8 and 6.3 points. In the corpus totals (Online Appendix C, Table C5), each frontier model on its own results in totals that differ from the gold-based ones; for obligation, Claude's are lower (25,079 vs.\ 25,696) and Astra's significantly higher (27,589). Their combination, however, comes close to the gold standard (12,285 vs.\ 12,515 ambitious and 26,323 vs.\ 25,696 obligatory articles). The confidence intervals based on the silver standard are less than half as wide as those based on the gold standard because they rest on six times as many articles. They are conditional on the silver standard, however. That the two providers' readings bracket the expert's is encouraging, but it cannot be taken for granted. \citet{egami2026debiased} show that imperfect measurements can replace a gold standard if there are at least three of them and their errors are independent given the true label and observed text features. Our average of two labels rests on no such assumption: if both models misread the codebook in the same way, their average inherits the misreading.

\section{Practical Guidance and Limitations}

Our results suggest four guidelines. First, frontier models can provide a silver standard large enough to model where an open-weight model errs. In our application, 2,505 silver-coded texts predicted the open-weight model's deviations from the expert about as well as or better than about 500 expert-coded texts, and the chapter-level results were similar. We compare a larger silver with a smaller expert sample because the former takes much less time to produce.

Second, human coding remains useful to refine the codebook until frontier models and researcher agree on clear cases \citep{halterman2026what, nakamura2026observational} and to audit the silver standard, separately for each open-weight label. Relying on a silver standard thus involves a trade-off: it offers many more labels and hence a more precise error model, at the risk of a systematic deviation from the intended classification. An audit limits this risk, because gross misreadings show up even in small audit samples. Smaller deviations may go undetected and are not reflected in the intervals. In our application, the gain in precision came with corpus totals within 3\% of the expert-based ones, but whether it outweighs such deviations cannot be judged from the silver standard alone.

Third, it likely makes more sense to use two frontier models from different providers rather than repeated runs of one. A second model flags difficult texts and can offset the first one's reading of the codebook. A larger sample improves the error model, but in our application with diminishing returns beyond about 1,000 texts. If texts are nested in larger units, several texts per unit should be sampled so that clustering can be estimated.

Fourth, our approach benefits from investing in a few covariates that predict classification difficulty. In our application, once calibrated, the open-weight model's self-reported probability was the most informative covariate, whereas its ratings of its labels as clear or borderline were uninformative. A dictionary signal needs to work equally well across the corpus, for instance in all of its languages if, as in our application, it covers several.

A few limitations of our approach are worth mentioning. First, it corrects toward the silver standard, which may deviate from a potential gold standard (Section~\ref{sec:downstream}). Second, the covariates are likely to capture only part of the variation in classification difficulty across texts. Third, where the error model underestimates errors, the intervals are too narrow. Finally, high run-to-run consistency does not guarantee that a silver standard can be reproduced once models are retired. 

\section{Conclusion}

Open-weight models make it affordable to classify large corpora, at the price of more errors. Because these errors differ from text to text, frontier models can serve as a silver standard that is cheap enough to model this heterogeneity. A simple Monte Carlo procedure can then carry the resulting text-specific error probabilities into downstream quantities. In our application, this produced results close to those based on an expert coding and intervals that reflect where texts are hard. We suggest that researchers who would otherwise use a gold standard only to report an F1 score invest instead in a silver standard and text-specific error propagation.

\FloatBarrier
\singlespacing
\bibliographystyle{apsa-fwc}
\bibliography{references_silver}

\end{document}


\begin{center}
\Large Online Appendix\\[6pt]
\large Not All Texts Are Equally Hard: Propagating Text-Specific Classification Error with a Frontier-Model Silver Standard\\[6pt]
\end{center}

\onehalfspacing

\section{Method Details}
\label{app:method}

\subsection{Error Model}

The outcome of the error model is $D_i = |s_i - \hat{y}_i|$, where $s_i$ is the average of the two frontier-model labels. $D_i$ is 1 when both frontier models disagree with the open-weight label, 0 when both agree with it, and 0.5 when only one of them disagrees. Because of this intermediate value, we use a fractional logistic regression, that is, a logistic regression estimated by binomial quasi-likelihood \citep{papke1996econometric}. The predictors are the open-weight label $\hat{y}_i$ (which allows false positives and false negatives to occur at different rates) and the covariates $X_i$.

When disagreements are few, an ordinary logistic regression with several covariates overfits: it mistakes chance patterns for real differences in difficulty, so that its predicted error probabilities are too low for texts that look easy and too high for texts that look hard. We therefore place normal priors centered on zero on the coefficients of the (rescaled) covariates and of the topic indicators and use the posterior mode as the estimate \citep{gelman2008weakly}. The coefficients of the GPT-OSS labels receive a vague prior (scale 10), so that the model reproduces the separate error rates for positive and negative labels. The prior scale is chosen without a gold standard: for each candidate scale (0.1, 0.25, 0.5, 1, 2.5), we predict the disagreements with the silver standard by five repetitions of 10-fold cross-validation and choose the scale whose out-of-fold predictions have a calibration slope closest to 1 \citep{vancalster2019calibration}. This leads to scales of 0.5 (ambition) and 1 (obligation), both on the 2,505 training articles and on all 3,000 articles. For the gold-trained models in Table 1, we use the scale with the best cross-validated result within the 495 expert-coded articles (0.5 for both tasks), an optimistic choice. Figure 2, Table~\ref{tab:error_calibration}, and the gold-based propagation use the same scales as the silver-based models. Shrinkage matters most when disagreements are few: trained on 250 silver-coded articles, the obligation model without shrinkage gives too spread-out predictions, which shrinkage corrects; with 2,505 articles, the choice hardly matters (Section~\ref{app:shrink}).

\subsection{Propagation}

For the corpus, the error models are fitted to all 3,000 articles of the silver-standard sample (or to the 495 expert-coded articles) and weighted to the corpus by the sampling design. We fit each model to 1,000 bootstrap samples, stratified by the sampling strata, and keep the posterior mode of each fit. Each of the 2,000 Monte Carlo draws uses one of these fits to compute $\pi_i$ for every article and flips each GPT-OSS label with probability $\pi_i$. The same random numbers are used for all error models, which reduces the simulation noise in the differences between them. The pseudo-chapter check (Section~\ref{app:chapters}) uses bootstrap fits in the same way, of the models trained on the 2,505 articles without expert coding.

\subsection{Regression Inference}

For quantities computed directly from the labels of a given corpus, such as counts, shares, or indices, the procedure in the main text suffices. Regression analyses that use the labels as an outcome or explanatory variable require two further steps \citep{blackwell2017unified}. First, each simulated dataset leads to not only a coefficient estimate but also its sampling variance. The spread of the $M$ estimates captures only the uncertainty about the labels, so the two sources need to be combined, for example with Rubin's rules: the total variance is the average within-draw variance plus the between-draw variance multiplied by $1 + 1/M$ \citep{rubin1987multiple}. Second, the error model needs to include the other variables of the regression, at least those that might be related to classification errors. If errors depend on a variable that the error model omits, the imputed labels do not preserve the relationship between that variable and the labels, and the regression coefficient can remain biased.

\subsection{Errors Clustered Within Agreements}
\label{app:cluster}

The silver-standard sample contains several articles from many agreements (209 agreements with at least five articles), which allows us to estimate whether GPT-OSS's errors cluster within agreements. For each frontier model, we estimate a logistic regression of the disagreement between GPT-OSS and that model on the text-specific covariates with an agreement-level random slope on $2\hat{y}_i - 1$ (\texttt{lme4}). A positive agreement effect thus raises the error probability of positive labels and lowers that of negative labels, pushing all labels of an agreement in the same direction. The standard deviation of this effect on the logit scale is 0.56 (Claude, $p < 0.001$) and 0.34 (Astra, $p = 0.05$) for ambition and 0.98 and 0.82 for obligation (both $p < 0.001$; likelihood-ratio tests). We propagate the rounded means (0.45 and 0.9) by drawing one effect per agreement in each Monte Carlo draw. This raises the standard deviation of chapter counts by 20\% (ambition) and 43\% (obligation) on average across chapters with at least ten articles; the mean width of the 95\% intervals of these chapters rises from 5.9 to 7.4 and from 5.0 to 7.6 articles. The corpus totals barely move, and their intervals widen by 13\% and 14\% (Table~\ref{tab:totals}). The standard deviation is propagated as a fixed value, the rounded mean of two separate estimates, so its estimation uncertainty is not carried forward. These cluster-adjusted intervals (shown for selected chapters in Figure~\ref{fig:chapters}) are therefore best read as a sensitivity analysis under an estimated dependence structure; unlike the independent version, they could not be checked against the expert coding. Figure 4 and Table~\ref{tab:coverage} assume independent errors, because this isolates the contribution of text-specific error rates and because the pseudo-chapter check, which mixes articles from different agreements, can only evaluate this version.

\section{Data and Coding}
\label{app:data}

\subsection{Corpus and Concepts}

We split the agreements in the DESTA dataset into articles, which yields 77,577 articles from 820 agreements; we exclude annexes, protocols, and other supplementary materials. GPT-OSS-20B assigned each article to one of seven topics (trade in goods, services, investment, intellectual property, public procurement, competition policy, standards) or to a residual category, using chapter and section headings as context. We treat these topic assignments as correct throughout, even if the error in this step could in principle be propagated as well; errors in this step would move articles between chapters. GPT-OSS-20B then classified the 35,947 articles in the seven topics as ambitious or not and as obligatory or not and, in separate calls, estimated the probability that each of them is ambitious and that it is obligatory (Section~\ref{app:gptoss}). Of these, 397 belong to agreements without a signature year in DESTA and are dropped, which leaves 35,550 articles. By chapter, we mean the articles of one agreement that GPT-OSS assigns to the same topic; the corpus contains 3,423 such chapters with, on average, 10.4 articles each.

An article is ambitious if it asks the parties to do something they would not do otherwise in order to integrate their markets, for example to eliminate substantially all tariffs on trade in goods, or to constrain anti-competitive conduct and state aid so that domestic firms and firms of the other party compete on equal terms. Articles that only define terms, require transparency, express a general willingness to cooperate, set up institutions with little market-opening effect, or add exceptions are not ambitious. An article is obligatory if it imposes at least one clear duty or prohibition on a party, rather than only expressing intentions, encouraging cooperation, or defining terms. The two concepts are distinct: an article can, for instance, oblige the parties to exchange information without being ambitious.

\subsection{Silver-Standard Sample and Frontier-Model Coding}

The silver-standard sample consists of 3,000 articles from 560 agreements. It is stratified by topic and by the ambition label assigned by GPT-OSS, with 214 or 215 articles in each of the 14 strata. It combines an earlier validation sample of 500 articles, five of which belong to agreements without a signature year and are dropped, with 2,505 articles drawn later from the same strata. Design weights (stratum size in the corpus divided by stratum size in the sample) weight the sample to the corpus.

Claude Opus 5.5 \citep{anthropic2026opus55} and GPT-6 Astra \citep{openai2026astra} coded every article once. Both models worked in the providers' desktop apps with default settings. They received the same definitions as GPT-OSS-20B (Section~\ref{app:prompts}), written instructions, the article text, its headings, and the topic assigned by GPT-OSS, which determined the ambition prompt. The instructions asked them to judge each article independently, not to use keyword rules or scripts to assign labels, to rate each label as clear or borderline, to give a one-sentence justification, and to save their progress in batches. They also required a label for every article; texts that could not be read were to receive the most plausible label and be rated borderline. Claude Opus 5.5 coded the sample on 17 October 2026, GPT-6 Astra on 17 and 18 October 2026. Both models returned an admissible label for all 3,000 articles. The labels are part of the replication materials. The silver standard is the average of the two labels.

\subsection{Human Coding and Earlier Model Runs}

For 495 of the 3,000 articles, which form a stratified random subset, one of the authors coded the articles without access to the model and research-assistant labels; we treat this expert coding as the gold standard. Two research assistants coded the same articles using the same instructions. In addition, Claude Opus 5 \citep{anthropic2026opus5}
(an earlier version of the model used for the silver sample) coded these articles six times in an earlier round, in which it also chose the topic itself. We use these runs only to assess how consistent repeated runs are.

\subsection{Covariates and Dictionaries}

The covariates in the fractional regression model are the topic, the language of the text (English or not), a dictionary signal, and GPT-OSS's self-reported probability that its label is wrong (Section~\ref{app:gptoss}). The dictionaries, developed for this project, consist of regular expressions in English, Spanish, French, and Arabic (Table~\ref{tab:dictionaries}). The language of each article is detected automatically (\texttt{py3langid}, applied to the first 2,000 characters): 83\% of the articles are in English, 15\% in Spanish, and 1\% in French (and 14 articles in Arabic). For the remaining 1.5\%, most of which the language detector assigns to languages close to French or Spanish (such as Walloon or Catalan), all four dictionaries are applied and the highest count is kept. Patterns are matched regardless of case, on the text with and without accents.

For ambition, each of the seven topics has its own list of 8 to 13 cues for the subject matter of market-opening commitments in that topic: for trade in goods, for instance, the elimination of tariffs, duty-free treatment, quotas, or national treatment; for investment, expropriation, fair and equitable treatment, or investor-state dispute settlement. The dictionary classifies an article as ambitious if at least one cue of its topic (as assigned by GPT-OSS) occurs. This is a crude rule: a cue shows that an article deals with a subject on which ambitious commitments are possible, not that it contains such a commitment. Against the expert coding, the dictionary's verdict is correct for 61\% of the 495 articles ($\kappa = 0.23$), compared with 82\% for GPT-OSS. The dictionary is therefore not a competitor to the language model. The signal in the error model is whether its verdict contradicts the GPT-OSS label, which is the case for 40\% of the expert-coded articles. Where it does, GPT-OSS's ambition error rate is 24\%, compared with 14\% where it does not.

For obligation, the dictionary counts duty cues (such as ``shall'', ``must'', ``undertake to'', or ``ensure that'') and prohibition cues (such as ``shall not'', ``may not'', or ``no Party shall''); duty cues that are negated (``shall'' in ``shall not'' or ``no Party shall'') are not counted as duties. Because Spanish and French treaties typically express obligations in the future tense (``cada Parte otorgará'', ``les Parties appliqueront''), these dictionaries also count verbs in the future indicative, and the French dictionary counts the present tense after a treaty subject (``Chaque Partie accorde''). The signal is the log of one plus the number of cues. The count alone separates obligatory from non-obligatory articles well (AUC of 0.83 against the expert coding; 0.84 for English and 0.79 for other languages): only 5\% of the articles that the expert codes as obligatory contain no cue, but 55\% of those coded as not obligatory contain at least one, for instance in a definition or an exception. Among the articles that GPT-OSS labels obligatory, its error rate falls from 16\% for articles with at most one cue to 9\% for articles with two or three and 0\% for articles with more than three.

Many mandatory-language cues should make an ``obligatory'' label more credible and a ``not obligatory'' label less credible, so the obligation error model lets the effect of the cues differ between the two GPT-OSS labels. We chose this specification over one with a common effect by cross-validation against the silver standard within the 2,505 training articles (mean out-of-sample log score of $-0.242$ with and $-0.249$ without the interaction). For ambition an interaction made no difference ($-0.423$ in both cases). Against the gold standard, the obligation model without the interaction reaches an AUC of 0.83 and reduces the Brier score by 12.3\% (with the interaction: 0.85 and 14.5\%). Because the sample is stratified by GPT-OSS's ambition label, the obligation error model also includes this label.

\section{Additional Results}
\label{app:results}

\subsection{Coders}

Where Claude Opus 5.5 and GPT-6 Astra agree, which is the case for 92\% of the expert-coded articles, their common label is correct in 96\% of cases for both tasks (Table~\ref{tab:coders}). Because the sample over-represents articles that GPT-OSS labels ambitious, we also re-weighted the accuracies to the corpus. On average, the conclusion does not change: Claude Opus 5.5 reaches 93\% (ambition) and 94\% (obligation), GPT-6 Astra 92\% and 90\%, the research assistants 87\% and 94\% (ambition) and 91\% and 92\% (obligation), and GPT-OSS-20B 85\% and 90\%. Although the earlier Opus 5 runs chose the topic themselves, Claude Opus 5.5 agrees with their majority at $\kappa = 0.89$ (ambition) and $0.85$ (obligation). The two frontier models agree with each other at $\kappa = 0.82$ and $0.76$ on the 3,000 articles, less than two runs of the same model but more than the two research assistants. For obligation, the expert codes 79.6\% of the articles as obligatory, the two research assistants 70.1\% and 82.2\%, Claude Opus 5.5 77.2\%, GPT-6 Astra 84.0\%, and GPT-OSS-20B 84.0\%.

\begin{table}[htbp]
\centering
\caption{Agreement of each coder with the gold standard}
\label{tab:coders}
\small
\begin{tabular}{lcccc}
\toprule
 & \multicolumn{2}{c}{\textbf{Ambition}} & \multicolumn{2}{c}{\textbf{Obligation}} \\
\cmidrule(lr){2-3} \cmidrule(lr){4-5}
\textbf{Coder} & Accuracy & $\kappa$ & Accuracy & $\kappa$ \\
\midrule
GPT-OSS-20B (open-weight) & 82\% & 0.65 & 92\% & 0.73 \\
\addlinespace
Claude Opus 5.5 & 93\% & 0.87 & 94\% & 0.82 \\
GPT-6 Astra & 91\% & 0.82 & 92\% & 0.72 \\
Both frontier models, where they agree & 96\% & 0.92 & 96\% & 0.87 \\
\addlinespace
Research assistant 1 & 87\% & 0.75 & 88\% & 0.70 \\
Research assistant 2 & 93\% & 0.85 & 93\% & 0.78 \\
\midrule
\multicolumn{5}{l}{\textit{Agreement between coders ($\kappa$, ambition / obligation)}} \\
\quad Two research assistants & \multicolumn{4}{l}{0.63 / 0.51} \\
\quad Two runs of Claude Opus 5 (mean over pairs of six runs) & \multicolumn{4}{l}{0.92 / 0.89} \\
\quad Claude Opus 5.5 and Claude Opus 5 (majority of six runs) & \multicolumn{4}{l}{0.89 / 0.85} \\
\quad Claude Opus 5.5 and GPT-6 Astra (3,000 articles) & \multicolumn{4}{l}{0.82 / 0.76} \\
\bottomrule
\end{tabular}
\caption*{\footnotesize Notes: 495 articles coded by the expert (gold standard), unless noted otherwise. Both frontier models, where they agree: 92\% (ambition) and 92\% (obligation) of the articles. Claude Opus 5 coded the same articles six times in an earlier round (3--3 ties excluded from the majority). $\kappa$: Cohen's kappa.}
\end{table}

\subsection{Signals of Difficulty}

\begin{figure}[htbp]
\centering
\includegraphics[width=0.9\linewidth]{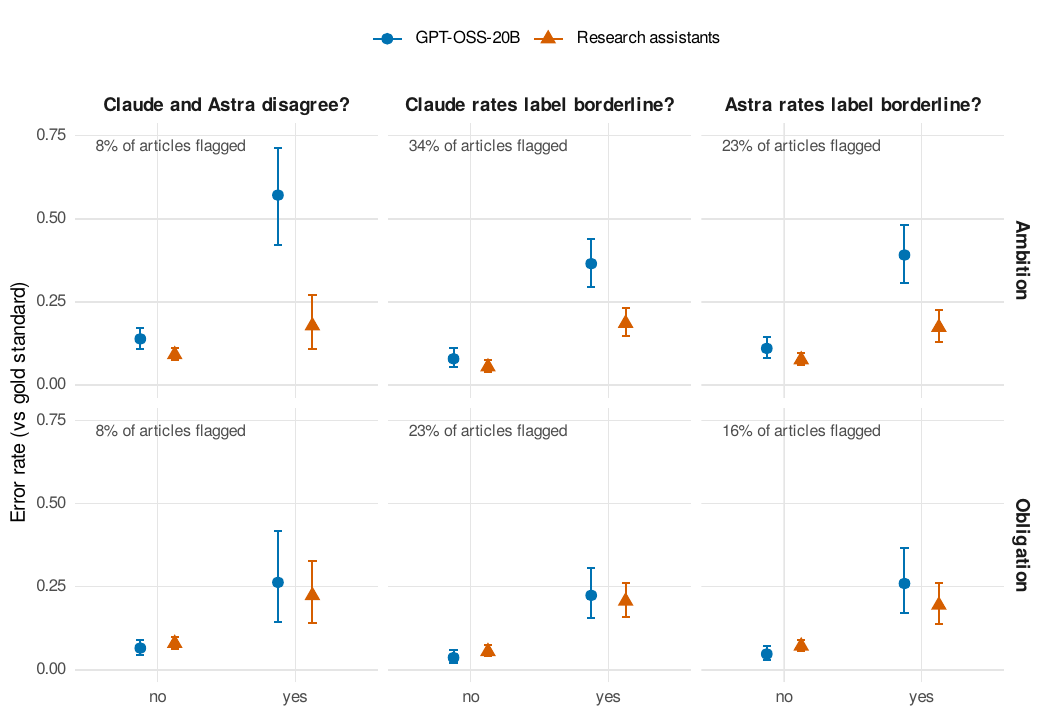}
\caption{Error rates of GPT-OSS-20B and the research assistants, by three signals of difficulty}
\label{fig:signals}
\caption*{\footnotesize Notes: 495 expert-coded articles. Error rates against the gold standard with 95\% Jeffreys intervals. Claude and Astra disagree: the labels of Claude Opus 5.5 and GPT-6 Astra differ. Claude (Astra) rates label borderline: the model rated its own label as borderline rather than clear. The research-assistant series has two observations per article. Percentages in each panel: share of articles flagged.}
\end{figure}

Figure~\ref{fig:signals} shows that three signals of difficulty flag articles on which GPT-OSS-20B and the research assistants err more often: the two frontier models disagree (8\% of the expert-coded articles for both tasks), Claude rates its label as borderline (34\% for ambition and 23\% for obligation), and Astra rates its label as borderline (23\% and 16\%). For ambition, the error rate of GPT-OSS-20B rises from 14\% to 57\% when the two frontier models disagree, from 8\% to 37\% when Claude rates its label as borderline, and from 11\% to 39\% when Astra does. The error rates of the research assistants rise from 9\% to 18\%, from 5\% to 19\%, and from 8\% to 17\%. For obligation, the error rate of GPT-OSS-20B rises from 7\% to 26\%, from 4\% to 22\%, and from 5\% to 26\%. All differences are statistically significant at $p < 0.01$ (standard errors clustered by agreement). Disagreement between the frontier models flags only about a quarter of the errors of GPT-OSS-20B (28\% for ambition and 25\% for obligation), whereas a borderline rating by either model flags about three quarters (76\% and 75\%), at the price of flagging more articles (39\% and 28\%).

\subsection{Error-Model Coefficients}

Table~\ref{tab:error_calibration} reports the estimates shown in Figure 2 of the main text. For articles that GPT-OSS labels not obligatory, additional cues do not make an error significantly more likely (silver: 0.21, gold: $-0.33$). For ambition, the silver standard and the expert code the same share of articles as ambitious (46\%), even though the error models estimated against them differ. An audit of the silver standard should therefore compare silver and human labels separately for each label of the open-weight model.

\begin{table}[htbp]
\centering
\caption{Predicting GPT-OSS's deviations from the silver and the gold standard}
\label{tab:error_calibration}
\small
\begin{tabular}{lcccc}
\toprule
 & \multicolumn{2}{c}{\textbf{Ambition}} & \multicolumn{2}{c}{\textbf{Obligation}} \\
\cmidrule(lr){2-3} \cmidrule(lr){4-5}
\textbf{Reference standard} & Silver & Gold & Silver & Gold \\
\midrule
GPT-OSS label = 1 & \makecell{0.31\\(0.11)} & \makecell{0.21\\(0.30)} & \makecell{1.98\\(0.26)} & \makecell{2.71\\(0.86)} \\[2pt]
GPT-OSS ambition label = 1 & -- & -- & \makecell{-1.29\\(0.19)} & \makecell{-0.66\\(0.51)} \\[2pt]
Dictionary contradicts label & \makecell{0.80\\(0.11)} & \makecell{0.59\\(0.22)} & -- & -- \\[2pt]
Mandatory-language cues (log) & -- & -- & \makecell{0.21\\(0.23)} & \makecell{-0.33\\(0.38)} \\[2pt]
Cues $\times$ GPT-OSS label = 1 & -- & -- & \makecell{-1.50\\(0.25)} & \makecell{-0.91\\(0.31)} \\[2pt]
Self-reported probability that label is wrong (logit) & \makecell{0.35\\(0.03)} & \makecell{0.32\\(0.07)} & \makecell{0.40\\(0.04)} & \makecell{0.49\\(0.13)} \\[2pt]
Non-English & \makecell{-0.06\\(0.14)} & \makecell{0.59\\(0.30)} & \makecell{0.01\\(0.20)} & \makecell{-0.29\\(0.43)} \\[2pt]
Topic fixed effects & Yes & Yes & Yes & Yes \\
\midrule
Deviations / $N$ & 502 / 3,000 & 87 / 495 & 286 / 3,000 & 40 / 495 \\
\bottomrule
\end{tabular}
\caption*{\footnotesize Notes: Fractional logistic regressions of GPT-OSS's deviation from the reference (silver: average of the Claude Opus 5.5 and GPT-6 Astra labels; gold: expert coding), weighted to the corpus, with shrinkage priors on the covariates (Online Appendix A); bootstrap standard errors in parentheses. Deviations: sum of the dependent variable.}
\end{table}

\subsection{Hold-Out Validation}

For the comparison of silver- and gold-trained models in the main text, we resample agreements (2,000 bootstrap replications). The predictions of the gold-trained models are averaged over the 20 repetitions of the cross-validation, and the AUC is computed over all 495 articles. The gold-trained models then reduce the Brier score by 7.2\% (ambition) and 10.3\% (obligation) and reach an AUC of 0.70 and 0.79. Table 1 instead averages the metrics over the repetitions (the AUC over folds), which gives 6.7\% and 10.3\% and 0.70 and 0.80.

The calibration slopes of the silver-trained text-specific models against the gold standard are 1.28 (ambition; the predictions are somewhat too compressed) and 1.01 (obligation). Overall, these models overstate GPT-OSS's obligation error rate by 1.1 percentage points and understate its ambition error rate by 0.9 points (bias column in Table 1). Trained against Claude alone, the text-specific model predicts the errors of individual articles at least as well as against the combination (AUC of 0.72 and 0.82; Brier-score reductions of 8.9\% and 16.8\%), but it overstates GPT-OSS's obligation error rate by 1.3 percentage points. Trained against Astra alone, it ranks articles about as well (0.72 and 0.83), but reduces the Brier score for obligation by only 8.5\%. Section~\ref{app:gptoss} compares alternative sets of covariates.

\subsection{Shrinkage and Sample Size}
\label{app:shrink}

To assess the role of shrinkage and sample size, we train the text-specific model on random subsamples of the 2,505 training articles (20 subsamples per size) and evaluate it on the 495 expert-coded articles. The prior scale is chosen by the calibration check within each subsample (one repetition of 5-fold cross-validation); the full training sample uses the scale of the main procedure. Trained on 250 silver-coded articles, a logistic regression without shrinkage overfits for obligation: its predictions are too spread out (calibration slope of 0.65, where 1 is ideal), and it reduces the Brier score by 7.0\%, compared with 8.6\% with shrinkage (calibration slope of 0.90). For ambition, shrinkage makes little difference at this sample size (5.0\% with and 5.2\% without). With 2,505 training articles, the choice hardly matters (8.6\% and 14.5\% with shrinkage, 8.8\% and 14.4\% without). The reduction in the Brier score rises from 5.0\% with 250 training articles to 6.8\% with 500, 8.1\% with 1,000, 8.4\% with 1,500, 8.6\% with 2,000, and 8.6\% with 2,505 for ambition, and from 8.6\% to 9.1\%, 13.7\%, 14.0\%, 14.4\%, and 14.5\% for obligation.

\subsection{GPT-OSS's Self-Reported Probabilities and Alternative Specifications}
\label{app:gptoss}

In separate calls, we asked GPT-OSS-20B to estimate the probability (0 to 100) that each article of the corpus is ambitious and that it is obligatory, using the definitions of the label prompts (Section~\ref{app:prompts}). We developed these prompts after an attempt to have GPT-OSS rate its labels as clear or borderline had failed: in two runs on the 3,000 articles of the silver-standard sample, it rated only 3 and 7 of its obligation labels as borderline. The probabilities cluster at a few values (most often 5, 10, 15, 90, 95, and 100). Thresholded at 50, they differ from the original GPT-OSS label for 7\% (ambition) and 5\% (obligation) of the articles in the corpus. As a covariate, we use GPT-OSS's self-reported probability that its original label is wrong ($p$ for articles labeled 0, $1-p$ for articles labeled 1) on the logit scale, truncated at 1\% and 99\%. On its own, this variable ranks the articles on which GPT-OSS's label deviates from the expert with an AUC of 0.69 (ambition) and 0.79 (obligation), compared with 0.58 and 0.71 for the dictionary signal and 0.73 and 0.76 for a borderline rating by either frontier model. The probabilities are somewhat overconfident: of the articles that GPT-OSS rates as 75 to 90\% obligatory (mean: 89\%), the silver standard codes 70\% as obligatory; for ambition, the corresponding figures are 88\% and 81\%. They also vary between runs: compared with an earlier run on the 3,000 sampled articles, the probabilities are identical for 50\% (ambition) and 61\% (obligation) of the articles, correlate at 0.89 and 0.91, and fall on the same side of 50 for 92\% and 97\%. Averaging several runs might therefore strengthen the covariate.

Table~\ref{tab:specs} compares the main error model with alternative specifications, by cross-validation against the silver standard, the criterion we use to choose a specification, and by the hold-out against the expert. Leaving out GPT-OSS's self-reported probability worsens the fit most, leaving out the dictionary signal less so. Adding signature year and article length barely changes the log score (by about 0.001) and has mixed effects in the hold-out (skill $+0.7$ points for ambition, $-1.2$ points for obligation); we therefore omit them. The frontier models' borderline ratings would improve the model considerably, but in our application we produced them only for the sample and thus cannot propagate them to the full corpus.

The last two rows of Table~\ref{tab:specs} report how much the error model adds to the self-reported probabilities. Used directly as error probabilities, they rank the articles about as well as a model with only the GPT-OSS label and the probability (AUC of 0.69 and 0.79), but they are far too extreme (calibration slopes of 0.36 and 0.48, where 1 is ideal), so that they predict GPT-OSS's errors worse than a single error rate (Brier score 12.6\% and 3.4\% higher). Calibrated against the silver standard, the same information reduces the Brier score by 5.5\% and 8.4\%; the full model, by 8.6\% and 14.5\%. Summing the self-reported probabilities over the corpus gives 12,016 ambitious and 27,862 obligatory articles, compared with 11,326 and 28,046 GPT-OSS labels and 12,285 and 26,323 after the silver-based correction (gold-based: 12,515 and 25,696). At the chapter level, the shares obtained by summing the self-reported probabilities differ from the gold-based corrected shares by 3.4 (ambition) and 6.1 (obligation) percentage points on average, the raw GPT-OSS shares by 4.8 and 6.3 points, and the silver-based corrected shares by 1.2 and 1.9 points.

\begin{table}[htbp]
\centering
\caption{Alternative specifications of the error model}
\label{tab:specs}
\small
\begin{tabular}{lcccccc}
\toprule
 & \multicolumn{3}{c}{\textbf{Ambition}} & \multicolumn{3}{c}{\textbf{Obligation}} \\
\cmidrule(lr){2-4} \cmidrule(lr){5-7}
\textbf{Error model} & Log score & AUC & Skill & Log score & AUC & Skill \\
\midrule
Main model (Table 1) & -0.424 & 0.72 & 8.6 & -0.242 & 0.85 & 14.5 \\
\quad without the self-reported probability & -0.442 & 0.65 & 4.1 & -0.267 & 0.77 & 6.8 \\
\quad without the dictionary signal & -0.432 & 0.70 & 6.1 & -0.256 & 0.81 & 8.5 \\
\quad with year and article length & -0.423 & 0.72 & 9.3 & -0.241 & 0.85 & 13.3 \\
\quad with the frontier models' borderline ratings & -0.386 & 0.81 & 18.0 & -0.215 & 0.88 & 18.9 \\
\addlinespace
Label and self-reported probability only & -0.432 & 0.68 & 5.5 & -0.257 & 0.79 & 8.4 \\
Self-reported probability used directly$^a$ & -0.505 & 0.69 & $-$12.6 & -0.298 & 0.79 & $-$3.4 \\
\bottomrule
\end{tabular}
\caption*{\footnotesize Notes: Log score: mean out-of-sample log score against the silver standard (5 repetitions of 10-fold cross-validation within the 2,505 training articles; higher is better). AUC and skill: hold-out against the expert coding of the 495 articles, as in Table 1. Main model: topic, language, dictionary signal, and GPT-OSS's self-reported probability that its label is wrong (for obligation, also the GPT-OSS ambition label). Borderline ratings: either frontier model rates its label as borderline; these exist only for the silver-standard sample. $^a$ No error model: the self-reported probability that the label is wrong (truncated at 1\% and 99\%) serves as the error probability; log score on the training articles.}
\end{table}

\subsection{Chapter-Level Results}
\label{app:chapters}

\begin{figure}[htbp]
\centering
\includegraphics[width=\linewidth]{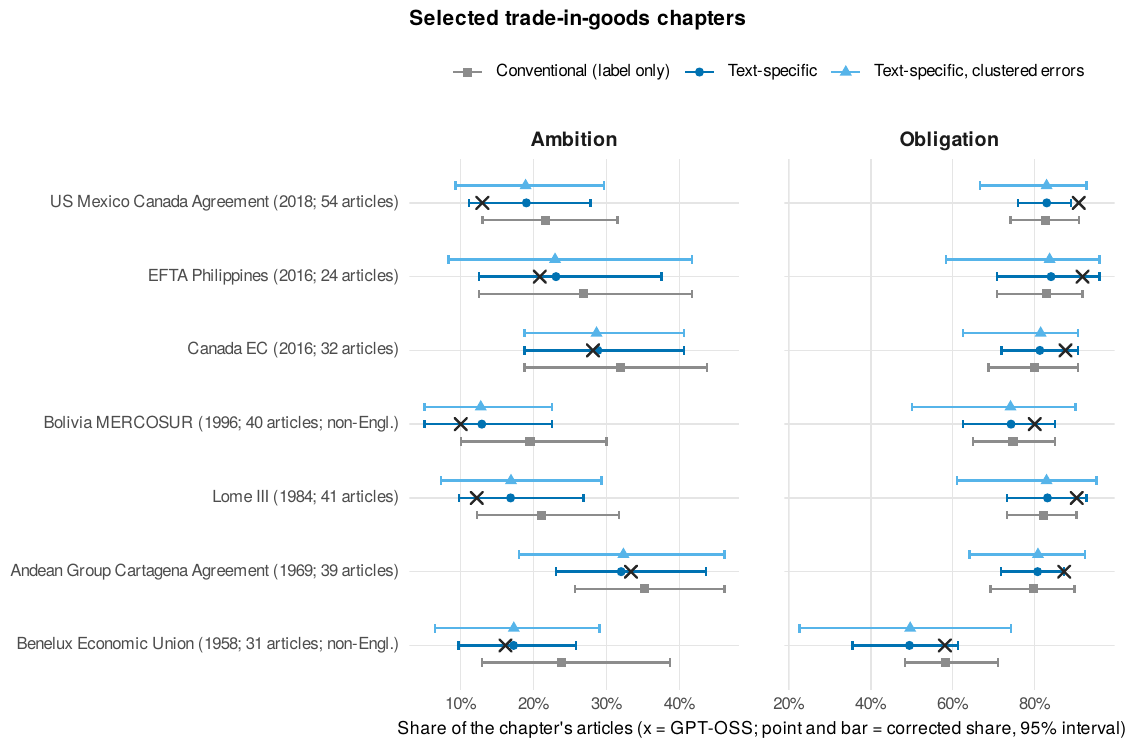}
\caption{Shares of ambitious and obligatory articles in selected trade-in-goods chapters}
\label{fig:chapters}
\caption*{\footnotesize Notes: Error models trained against the silver standard and propagated to 35,550 articles (2,000 draws). x: share according to GPT-OSS; points and bars: corrected share and 95\% interval under the conventional and the text-specific error model, assuming independent errors, and under the text-specific model with errors clustered within agreements (Section~\ref{app:cluster}).}
\end{figure}

\textit{Selected chapters.} In Figure~\ref{fig:chapters}, the conventional model raises the share of ambitious articles in all seven chapters, by 2 to 10 percentage points; the text-specific model raises it less in six of them and lowers it in the Andean Group chapter, in which the dictionary contradicts a third of GPT-OSS's labels. For obligation, the text-specific model lowers the share of obligatory articles in all seven chapters, by 6 to 9 percentage points. The conventional model lowers it by similar amounts in six chapters but leaves it unchanged in the French-language Benelux chapter, where the dictionary finds no mandatory-language cue in 81\% of the articles and GPT-OSS's self-reported probability that its labels are wrong is 21\% on average (median across chapters: 8\%). Whether the larger correction there is right depends on whether these signals reflect real errors or blind spots of the French dictionary and of GPT-OSS, which illustrates how much the text-specific model relies on its covariates. In Figure 4, the correlation between the log ratio of standard deviations and GPT-OSS's mean self-reported probability that the chapter's labels are wrong is 0.55 for both tasks (with the share of articles flagged by the dictionary: 0.62 and 0.50). In 10\% (ambition) and 29\% (obligation) of the chapters, the uncertainty under the text-specific model is at least a quarter larger or a fifth smaller than under the conventional model.

\textit{Coverage.} Table~\ref{tab:coverage} reports the pseudo-chapter check. For ambition, the text-specific intervals are narrower than the conventional ones in the easiest quintile (4.6 vs.\ 6.3 articles) and wider in the hardest (7.9 vs.\ 6.5 articles), and they cover the gold count in 100\% and 99\% of these pseudo-chapters (conventional: 100\% and 89\%). The text-specific model improves the continuous ranked probability score, a proper scoring rule for the full predictive distribution \citep{gneiting2007strictly}, by 12\% (ambition) and 47\% (obligation). The raw GPT-OSS count equals the gold count in only 30\% (ambition) and 48\% (obligation) of the pseudo-chapters, and it misses by 1.5 and 1.0 articles on average. The corrected counts from the text-specific model miss by 1.2 and 0.9 articles. The conventional correction misses by 1.3 and 1.6 articles; for obligation, it does worse than no correction, because it applies the same error rates to easy and hard articles.

\begin{table}[htbp]
\centering
\caption{Coverage of 95\% intervals for counts in pseudo-chapters of gold-coded articles}
\label{tab:coverage}
\small
\begin{tabular}{lcccccc}
\toprule
 & & & \multicolumn{2}{c}{\textbf{Coverage}} & \multicolumn{2}{c}{\textbf{Width}} \\
\cmidrule(lr){4-5} \cmidrule(lr){6-7}
\textbf{Pseudo-chapter} & Articles & Gold count & Conv. & Text-sp. & Conv. & Text-sp. \\
\midrule
\multicolumn{7}{l}{\textit{Ambition}} \\
\quad Quintile 1 (easiest) & 19.8 & 6.8 & 100\% & 100\% & 6.3 & 4.6 \\
\quad Quintile 2 & 19.8 & 9.2 & 99\% & 98\% & 6.4 & 5.3 \\
\quad Quintile 3 & 19.8 & 10.0 & 97\% & 96\% & 6.5 & 6.1 \\
\quad Quintile 4 & 19.8 & 9.0 & 97\% & 98\% & 6.5 & 6.8 \\
\quad Quintile 5 (hardest) & 19.8 & 10.6 & 89\% & 99\% & 6.5 & 7.9 \\
\quad English & 20.1 & 9.6 & 98\% & 98\% & 6.5 & 6.2 \\
\quad Non-English & 18.6 & 7.4 & 94\% & 97\% & 6.2 & 6.2 \\
\multicolumn{7}{l}{\textit{Obligation}} \\
\quad Quintile 1 (easiest) & 19.8 & 19.6 & 100\% & 100\% & 4.3 & 1.0 \\
\quad Quintile 2 & 19.8 & 18.8 & 99\% & 92\% & 4.7 & 2.2 \\
\quad Quintile 3 & 19.8 & 17.2 & 100\% & 99\% & 5.0 & 3.8 \\
\quad Quintile 4 & 19.8 & 12.8 & 97\% & 99\% & 5.2 & 5.1 \\
\quad Quintile 5 (hardest) & 19.8 & 10.4 & 64\% & 95\% & 5.4 & 7.2 \\
\quad English & 20.1 & 15.9 & 99\% & 99\% & 5.1 & 4.3 \\
\quad Non-English & 18.6 & 15.0 & 98\% & 98\% & 4.9 & 4.7 \\
\bottomrule
\end{tabular}
\caption*{\footnotesize Notes: Error models trained against the silver standard on the 2,505 articles without expert coding. The 495 gold-coded articles are grouped into pseudo-chapters of about 20 articles within quintiles of predicted difficulty (from covariates only) or by language; 100 random groupings. Coverage: share of pseudo-chapters whose gold-standard count of ambitious (obligatory) articles lies inside the 95\% interval. Width in articles. Conv.: conventional model (error depends only on the GPT-OSS label); Text-sp.: text-specific model. Coefficient uncertainty: 1,000 stratified bootstrap fits, as for the corpus.}
\end{table}

\textit{Silver versus gold standard.} Expressed as shares of a chapter's articles, the silver-based corrected estimates differ from those based on an error model trained against the expert coding by 1.2 (ambition) and 1.9 (obligation) percentage points on average, and by at most 3.0 and 3.6 points in 90\% of chapters (maximum: 10 and 7 points). For ambition, the silver-based shares are somewhat lower than the gold-based ones in non-English chapters (mean difference of $-2.7$ points, English: $-0.3$); for obligation, they are higher in both ($+1.3$ and $+1.9$ points). The gold-based corrected count lies inside the silver-based interval in every chapter, and the widths of the silver- and gold-based intervals correlate at 0.92 and 0.89.

\textit{Corpus totals.} For obligation, the Claude-based correction lowers the total number of obligatory articles from 28,046 to 25,079, the Astra-based correction only to 27,589, and the gold-based correction to 25,696 (Table~\ref{tab:totals}). The difference between the Astra-based and the gold-based totals is statistically distinguishable from zero (1,893, 95\% interval 577 to 3,096); that between the Claude-based and the gold-based totals is not ($-617$, from $-1{,}849$ to $604$). For ambition, the totals based on the two frontier models (11,820 and 12,751) bracket the gold-based one (12,515). The differences between the combined silver standard and the gold-based totals are $-230$ ($-1{,}600$ to $1{,}089$) for ambition and 627 ($-607$ to $1{,}806$) for obligation.

\FloatBarrier

\begin{table}[htbp]
\centering
\caption{Corpus-wide number of ambitious and obligatory articles, by reference standard}
\label{tab:totals}
\small
\begin{tabular}{lcc}
\toprule
& \textbf{Ambitious} & \textbf{Obligatory} \\
\midrule
GPT-OSS-20B labels, uncorrected & 11,326 & 28,046 \\
\addlinespace
\multicolumn{3}{l}{\textit{Corrected, error model trained against:}} \\
\quad Claude Opus 5.5 & 11,820 [11,319, 12,300] & 25,079 [24,579, 25,565] \\
\quad GPT-6 Astra & 12,751 [12,223, 13,289] & 27,589 [27,039, 28,129] \\
\quad Claude + Astra (silver standard) & 12,285 [11,838, 12,721] & 26,323 [25,866, 26,777] \\
\quad \quad errors clustered within agreements & 12,289 [11,780, 12,778] & 26,335 [25,818, 26,853] \\
\quad Expert coding (gold standard) & 12,515 [11,291, 13,786] & 25,696 [24,580, 26,917] \\
\bottomrule
\end{tabular}
\caption*{\footnotesize Notes: 35,550 articles. Text-specific error models (design-weighted, 1,000 bootstrap fits) propagated by Monte Carlo simulation (2,000 draws); mean and 95\% interval. Frontier models and their combination: 3,000 silver-standard articles; expert coding: 495 articles. Errors clustered within agreements: adds an agreement-level effect that shifts all labels of an agreement in the same direction (standard deviation of 0.45 for ambition and 0.9 for obligation on the logit scale, estimated from the silver-standard sample).}
\end{table}

\FloatBarrier
\section{Prompts and Instructions}
\label{app:prompts}

GPT-OSS-20B classified each article with a system prompt and a user prompt. There is one obligation prompt for all articles and one ambition prompt for each of the seven topics; the ambition prompts share the same structure and differ in their topic-specific examples. We reproduce the obligation prompt and the ambition prompt for competition policy, normalizing only the formatting (spacing, bullets, quotation marks, and headers); all prompts are part of the replication materials. Claude Opus 5.5 and GPT-6 Astra received the same definitions, in prompt files that differ from those for GPT-OSS-20B only in formatting and in the output format, together with written instructions. These specified the input (the article text, its headings, and the GPT-OSS topic, which determined the ambition prompt), the allowed labels, the rating of each label as clear or borderline, a one-sentence justification, and rules for the work: to judge each article independently and on the basis of the definitions, not to use keyword rules, scripts, or other models to assign labels, to code every article, and to save progress in batches. For the probabilities in Section~\ref{app:gptoss}, GPT-OSS-20B received prompts with the same definitions that ask for a probability instead of a label; we reproduce those for obligation and for ambition in competition policy.

\subsection*{Obligation}

\begin{promptbox}
\textbf{System prompt.} You are a text classifier. Your task is to classify articles from preferential trade agreements. For each article, determine whether it creates a binding legal obligation.

-- Obligation: The article imposes at least one clear, enforceable duty or prohibition on one or more parties (i.e., it requires or forbids specific conduct). This is typically signaled by mandatory language such as: must, shall, have to, required to, obliged to, bound to, undertake to, commit to, shall not, may not, prohibited from, not permitted, and forbidden.

-- Not\_Obligation: The article does not impose a clear, enforceable duty or prohibition. Instead, it is primarily aspirational, promotional, or cooperative (e.g., expressing intentions, goals, or best efforts) or purely descriptive/definitional. This is typically signaled by non-mandatory language such as: should, endeavor to, seek to, shall not prevent, aim to, encourage, or may.

You must classify each article with one of two labels:

-- ``Obligation'': contains at least one binding duty/prohibition

-- ``Not\_Obligation'': contains no binding duty/prohibition

Output format: ``Answer'': $<$``Obligation'' or ``Not\_Obligation''$>$, ``justification'': ``$<$brief explanation$>$''

\textbf{User prompt.} This is the article you need to analyze: \{article\_text\}

It concerns the following topic: \{topic\}

The name of the article is: \{article\_title\}

Classify this article as either ``Obligation'', or ``Not\_Obligation'' according to the instructions.
\end{promptbox}

\subsection*{Ambition: competition policy}

\begin{promptbox}
\textbf{System prompt.} You are a text classifier. Your task is to classify articles from preferential trade agreements. These articles concern competition policy. For each article, determine whether it is ``Ambitious'' or ``Not\_Ambitious''.

An ambitious (Ambitious) article aims for a high degree of market integration between the signatories. In competition policy, classify as ambitious when the article primarily seeks to constrain anti-competitive conduct in a way that promotes competitive neutrality between domestic and foreign firms from the parties, for example via binding commitments to maintain and effectively enforce competition laws, rules addressing cartels, abuse of dominance, and anti-competitive mergers, and/or specific disciplines on state aid/subsidies, state monopolies, or state-owned enterprises (SOEs) that prevent discriminatory or distortive treatment.

A non-ambitious (Not\_Ambitious) article does NOT aim for a high degree of market integration between the signatories. In competition policy, it may only define terms, only require transparency, rely mainly on general cooperation language, establish institutional or procedural mechanisms with little market-opening effect, or add flexibility, carve-outs, or exceptions.

You must classify each article with one of two labels:

-- ``Ambitious'': the article aims for a high degree of market integration between parties

-- ``Not\_Ambitious'': the article does NOT aim for a high degree of market integration between parties. If uncertain, also default to ``Not\_Ambitious''.

Output format: ``Answer'': $<$``Ambitious'' or ``Not\_Ambitious''$>$, ``justification'': ``$<$brief explanation$>$''

\textbf{User prompt.} This is the article you need to analyze: \{article\_text\}

The name of the article is: \{article\_title\}

Classify this article as either ``Ambitious'', or ``Not\_Ambitious'' according to the instructions.

Answer:
\end{promptbox}

\subsection*{Probability (GPT-OSS): obligation}

\begin{promptbox}
\textbf{System prompt.} You are a text classifier. Your task is to classify articles from preferential trade agreements.

Obligation Classification: Estimate the probability (0-100) that this article would be classified as Obligatory according to the definitions below.

An Obligatory article imposes at least one clear, enforceable duty or prohibition on one or more parties (i.e., it requires or forbids specific conduct). This is typically signaled by mandatory language such as: must, shall, have to, required to, obliged to, bound to, undertake to, commit to, shall not, may not, prohibited from, not permitted, and forbidden.

A Non-Obligatory article does not impose a clear, enforceable duty or prohibition. Instead, it is primarily aspirational, promotional, or cooperative (e.g., expressing intentions, goals, or best efforts) or purely descriptive/definitional. This is typically signaled by non-mandatory language such as: should, endeavor to, seek to, shall not prevent, aim to, encourage, or may.

Output format: Respond with only this JSON, with no other text: \{``Obligation\_Probability'': $<$integer from 0 to 100, the percent probability that the article is Obligatory$>$\}
\end{promptbox}

\subsection*{Probability (GPT-OSS): ambition, competition policy}

\begin{promptbox}
\textbf{System prompt.} You are a text classifier. Your task is to classify articles from preferential trade agreements.

Ambition Classification: These articles concern competition policy. Estimate the probability (0-100) that this article would be classified as Ambitious according to the definitions below.

An ambitious (Ambitious) article aims for a high degree of market integration between the signatories. In competition policy, classify as ambitious when the article primarily seeks to constrain anti-competitive conduct in a way that promotes competitive neutrality between domestic and foreign firms from the parties, for example via binding commitments to maintain and effectively enforce competition laws, rules addressing cartels, abuse of dominance, and anti-competitive mergers, and/or specific disciplines on state aid/subsidies, state monopolies, or state-owned enterprises (SOEs) that prevent discriminatory or distortive treatment.

A non-ambitious (Not\_Ambitious) article does NOT aim for a high degree of market integration between the signatories. In competition policy, it may only define terms, only require transparency, rely mainly on general cooperation language, establish institutional or procedural mechanisms with little market-opening effect, or add flexibility, carve-outs, or exceptions.

Output format: Respond with only this JSON, with no other text: \{``Ambitious\_Probability'': $<$integer from 0 to 100, the percent probability that the article is Ambitious$>$\}
\end{promptbox}

\subsection*{Clear or borderline (frontier models only)}

\begin{promptbox}
After deciding each label, rate how clear the case is. Do this separately for obligation and for ambition.

Clear: The article clearly meets, or clearly does not meet, the definition in the prompt. Another careful coder applying the same definition would almost certainly assign the same label.

Borderline: The decision is a close call: the article has features of both labels, the decisive wording is ambiguous or hedged, the text is incomplete or hard to read, or careful coders applying the same definition could reasonably disagree.

The rating must not change the label. First decide the label exactly as the prompt instructs (including its default rule), then rate the clarity of that decision. Use ``Borderline'' whenever the case is a close call; there is no target share.
\end{promptbox}

\FloatBarrier
\section{Dictionaries}
\label{app:dict}

Table~\ref{tab:dictionaries} summarizes the dictionaries. The Spanish, French, and Arabic ambition lists contain essentially the same terms as the English ones; the Spanish and French trade-in-goods lists add three patterns for tariff commitments phrased as prohibitions (``ninguna Parte podrá aplicar aranceles''). Patterns are applied with the Python \texttt{regex} module, ignoring case. All patterns, in all four languages, are part of the replication materials.

\begin{table}[htbp]
\centering
\caption{Dictionaries: number of patterns and cues}
\label{tab:dictionaries}
\footnotesize
\begin{tabular}{>{\raggedright\arraybackslash}p{2.5cm}cp{9.7cm}}
\toprule
\textbf{List} & \textbf{Patterns} & \textbf{Cues (English patterns, summarized)} \\
\midrule
\multicolumn{3}{l}{\textit{Ambition (one list per topic)}} \\
Trade in goods & 10/13/13/10 & \raggedright substantially all tariffs; elimination of tariffs or customs duties; duty-free treatment; quantitative restrictions and quotas; national treatment; most-favored nation; import and export licensing; fees, charges, and internal taxes; customs procedures, trade facilitation, and advance rulings \tabularnewline
Services & 11/11/11/11 & \raggedright market access; national treatment; most-favored nation; modes of supply (cross-border supply, commercial presence); right of establishment; economic needs tests and limits on the number of suppliers; monopolies and exclusive suppliers; foreign equity limits and legal form; domestic regulation, licensing, and qualifications; mutual recognition; temporary entry of business persons \tabularnewline
Investment & 10/10/10/10 & \raggedright establishment and admission; national treatment and most-favored nation; expropriation; compensation (prompt, adequate, and effective; fair market value); fair and equitable treatment and full protection and security; free transfers and repatriation; performance requirements and local content; senior management and nationality requirements; umbrella clause; investor-state dispute settlement and arbitration \tabularnewline
Intellectual property & 13/13/13/13 & \raggedright national treatment and most-favored nation; TRIPS; copyright and related rights; term of protection; patents and patent term extension; test-data protection; geographical indications; trademarks; trade secrets; enforcement, injunctions, and damages; border measures; criminal penalties, counterfeiting, and piracy; WIPO treaties (Berne, Paris, PCT, Madrid) \tabularnewline
Public procurement & 9/9/9/9 & \raggedright covered procurement, coverage, and thresholds; national treatment, non-discrimination, and most-favored nation; prohibition of discrimination by origin; open, selective, and limited tendering; publication of notices and time limits; qualification and award criteria; prohibition of offsets; review and bid-challenge procedures; e-procurement \tabularnewline
Competition policy & 10/10/10/10 & \raggedright competition law and authorities; anti-competitive conduct; cartels, price fixing, and bid rigging; abuse of dominance; merger control; state aid and subsidy disciplines; state-owned and public enterprises; competitive neutrality; monopolies and exclusive rights; procedural fairness, due process, and transparency \tabularnewline
Standards & 8/8/8/8 & \raggedright technical regulations, conformity assessment, and standards; SPS and TBT; least trade-restrictive measures; international standards (Codex, OIE, IPPC); science-based measures and risk assessment; equivalence and mutual recognition; notification, enquiry points, comment periods, and publication; good regulatory practice and regulatory cooperation \tabularnewline
\addlinespace
\multicolumn{3}{l}{\textit{Obligation}} \\
Duty & 10/15/14/8 & \raggedright shall; must; has/have to; need(s) to; is/are required, obliged, or bound to; undertake(s) to; commit(s) to; ensure that. Spanish and French also: verbs in the future indicative (``otorgar\'a'', ``appliqueront''), and in French the present tense after a treaty subject (``Chaque Partie accorde'') \tabularnewline
Prohibition & 7/8/8/8 & \raggedright shall not; must not; may not; is/are prohibited from; not permitted; forbidden; no Party shall/may; shall be prohibited. Spanish and French also: negated future indicative \tabularnewline
\bottomrule
\end{tabular}
\caption*{\footnotesize Notes: Patterns: number of regular expressions in English/Spanish/French/Arabic.}
\end{table}

\FloatBarrier
\singlespacing
\bibliographystyle{apsr}
\bibliography{references_silver}